\documentclass[letterpaper]{article}
\usepackage[draft]{aaai2026}
\usepackage{iftex}
\ifPDFTeX
\usepackage{times}
\usepackage{helvet}
\usepackage{courier}
\else
\usepackage{fontspec}
\fi
\usepackage[hyphens]{url}
\usepackage{graphicx}
\usepackage{natbib}
\usepackage{caption}
\ifdefined
\fi

\usepackage{booktabs}
\usepackage{amsmath}
\usepackage{amssymb}
\usepackage{mathrsfs}
\usepackage{multirow}
\usepackage{colortbl}
\usepackage{adjustbox}

\title{UniPLM: Unified Physical Language Model for Autonomous Driving}

\author{
  \textbf{Weixuan Qiao}\textsuperscript{\mdseries 1*},
  \textbf{Zichao Dong}\textsuperscript{\mdseries 2*\textdagger},
  \textbf{Xiaolu Liu}\textsuperscript{\mdseries 1}, \\
  \textbf{Xin Zhan}\textsuperscript{\mdseries 2},
  \textbf{Junbo Chen}\textsuperscript{\mdseries 2},
  \textbf{Jianke Zhu}\textsuperscript{\mdseries 1\textdaggerdbl}
}
\affiliations{
  \textsuperscript{\mdseries 1}Zhejiang University \qquad
  \textsuperscript{\mdseries 2}Udeer.AI
}

\begin{document}

\maketitle

\begingroup
  \renewcommand{\thefootnote}{\fnsymbol{footnote}}
  \footnotetext[1]{Equal contribution.\quad\textsuperscript{\textdagger}Project Leader.\quad\textsuperscript{\textdaggerdbl}Corresponding author.}
\endgroup

\begin{abstract}
    Recent advancements in Vision-Language Models (VLMs) and Generative World Models have catalyzed a paradigm shift in end-to-end autonomous driving. However, integrating these technologies is hindered by two limitations: the inherent lack of physical grounding in generalist VLMs, and the severe inference latency of sequential architectures. To bridge these gaps, we propose \textbf{UniPLM}, a unified framework that jointly integrates future scene generation, trajectory planning, and scene reasoning within a lightweight VLM backbone. To guarantee feasible planning and consistent high-fidelity generation, we introduce a \textit{Dual-Phase Spatiotemporal Fidelity Refinement} strategy to enhance future frame generation quality. Concurrently, a \textit{World Prior Injection} mechanism aggregates scene dynamics and injects them as direct priors into the Action Model, and a \textit{Physical Quantity Encoder} projects ego-status and trajectory constraints into the VLM,  grounding both generation and planning in physical realities. Extensive experiments demonstrate that, among reinforcement-learning-free methods, our compact 1B-parameter model establishes state-of-the-art performance, achieving an \textbf{89.7} PDM Score for closed-loop planning on the challenging NAVSIM benchmark, and an FID of \textbf{6.1} for future frame generation on the  NVIDIA PhysicalAI dataset. Additionally, task-specific modules design avoids catastrophic forgetting, preserving the robust scene reasoning capabilities of the foundation model.
\end{abstract}

\section{Introduction}
\label{sec:intro}

\begin{figure}[t]
  \centering
  \includegraphics[width=1\linewidth]{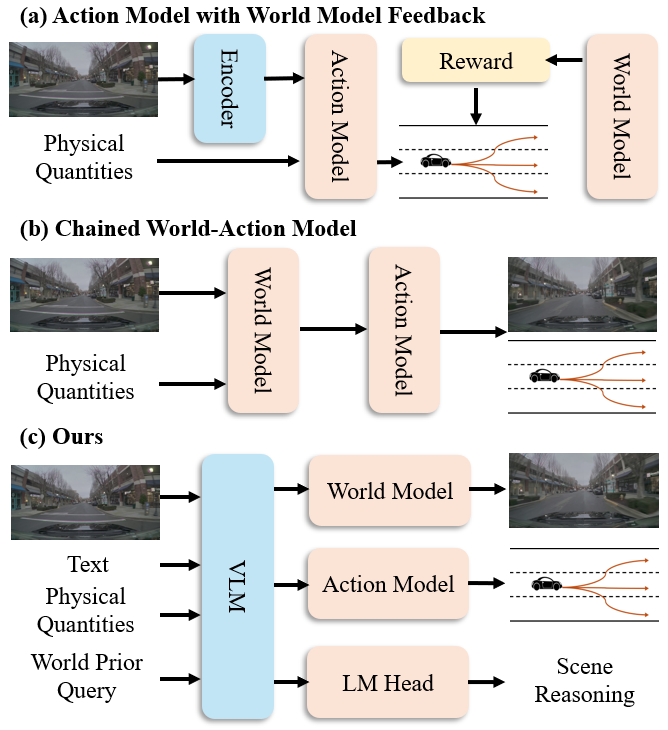}
  \caption{\textbf{Comparison of different world-model paradigms.}
  Our approach presents a VLM based decoupled World-Action Model, utilizing a unified vision-language backbone to process multi-modal inputs while decoupling future frame generation and action planning to achieve efficient scene reasoning and precise decision-making.
  }
  \label{fig:teaser}
\end{figure}

Recent advancements in multimodal Large Language Models (LLMs) and Vision-Language Models (VLMs) have catalyzed a paradigm shift in end-to-end autonomous driving~\cite{li2025recogdrive,tian2024drivevlm,zhou2025autovla}. By leveraging the extensive world knowledge and reasoning capabilities of foundation models, autonomous agents can now interpret complex driving scenarios and follow high-level user instructions. Concurrently, the emergence of generative World Models~\cite{vista,chen2025drivinggpt,zhang2025epona,li2025end} has empowered systems to predict future scene evolution.
Despite these strides, integrating VLMs and World Models into a unified, safety-critical driving system remains challenging due to two fundamental limitations.
First, while VLMs excel at high-level semantic reasoning, they inherently lack \textit{physical grounding} as noted in recent studies~\cite{zhang2026vlm4vla}.
Second, as illustrated in Fig.~\ref{fig:teaser}, existing integration strategies face a critical trade-off between interaction depth and inference efficiency.
\textit{Feedback-based architectures} (Fig.~\ref{fig:teaser}a), such as WoTE~\cite{li2025end}, employ an online evaluation mechanism in which pre-generated trajectory candidates are simulated and scored by a world model before execution.
\textit{Chained architectures} (Fig.~\ref{fig:teaser}b), such as DriveLaW~\cite{xia2025drivelaw}, adopt a serial paradigm where the planner relies on fully generated future frames. However, these sequential dependencies inherently introduce inference latency.

\begin{figure}[t]
  \centering
  \includegraphics[width=1\linewidth]{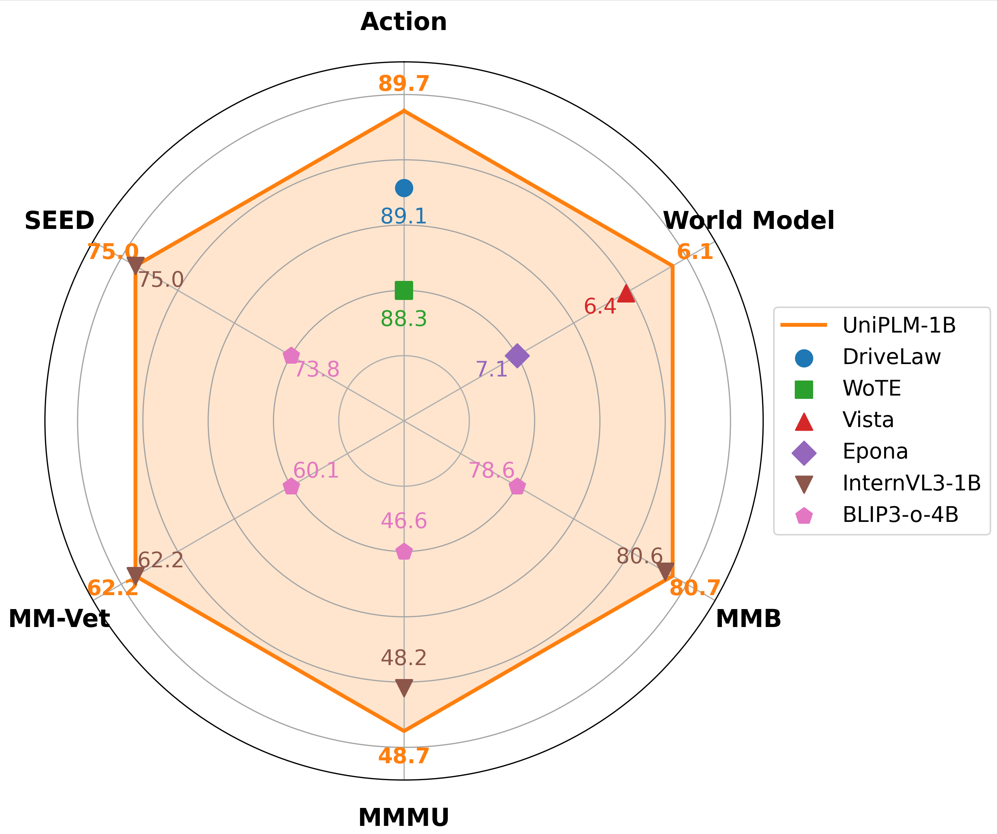}
  \caption{\textbf{Performance of UniPLM across multi-tasks.}
  }
  \label{fig:radar}
\end{figure}

To bridge these gaps, we propose \textbf{UniPLM}, a \textbf{Uni}fied \textbf{P}hysical \textbf{L}anguage \textbf{M}odel that jointly integrates future scene generation and trajectory planning within one VLM backbone.
As shown in Fig.~\ref{fig:teaser}c, unlike serial approaches that compromise real-time performance, UniPLM employs an efficient decoupled architecture. To overcome the information isolation of traditional decoupled designs, we introduce a \textit{World Prior Injection} mechanism: we formulate learnable world queries that aggregate spatiotemporal scene dynamics and inject them as direct priors into the Action Model, allowing our planner to anticipate ``imagined'' future hazards efficiently, without waiting for pixel-level frame generation.

Our framework achieves a trade-off between performance and computational efficiency. By building upon a pre-trained VLM backbone via a parameter-efficient adapter tuning strategy and integrating task-specific modules, our framework successfully adapts to the demands of autonomous driving without compromising the foundation model's inherent open-world understanding. Extensive experiments on the challenging NAVSIM benchmark demonstrate that, among reinforcement-learning-free methods, our compact 1B-parameter model establishes state-of-the-art performance, matching or surpassing baselines with significantly larger capacities (e.g., 8B scale). Furthermore, as illustrated in Fig.~\ref{fig:radar}, UniPLM-1B retains robust scene understanding and reasoning~\cite{tang2025unilip} across standard multimodal benchmarks, including SEED~\cite{li2023seed}, MMB~\cite{liu2024mmbench}, MMMU~\cite{yue2024mmmu}, and MM-Vet~\cite{yu2023mm}. To summarize, our main contributions are as follows:
\begin{itemize}
  \item \textbf{Unified Physical-Aware VLM.}
  We propose UniPLM, a lightweight VLM that jointly performs future frame generation, trajectory planning, and scene reasoning within one backbone.
  \item \textbf{World Prior Injection.}
  Our core mechanism injects world-model priors into the planner via learnable world queries, letting it anticipate future dynamics for markedly better planning performance without the latency of pixel-level frame synthesis.
  \item \textbf{Physical Grounding and Fidelity.}
  A Physical Quantity Encoder and a Dual-Phase Spatiotemporal Fidelity Refinement strategy ensure feasible planning and high-fidelity generation.
  \item \textbf{State-of-the-Art Performance.}
  Among RL-free methods, UniPLM sets a new state of the art on NAVSIM planning (89.7 PDMS) and future frame generation (6.1 FID) while preserving the backbone's reasoning ability.
\end{itemize}

\section{Related work}
\label{sec:related_work}

\subsection{End-to-End Autonomous Driving }
Recent end-to-end autonomous driving systems map raw sensor inputs to planned trajectories via unified frameworks. For example, UniAD~\cite{uniad} and TransFuser~\cite{chitta2022transfuser} unify perception and planning into cohesive systems, while VADv2~\cite{chen2024vadv2} and Hydra-MDP~\cite{li2024hydra} further refine these pipelines through vectorized probabilistic planning and multi-modal distillation. To address behavioral uncertainty and spatiotemporal dynamics, DiffusionDrive~\cite{liao2025diffusiondrive} employs truncated diffusion to improve trajectory diversity. Despite their success, their imitation-based nature limits long-tail generalization and lacks reasoning capabilities.

\subsection{Vision-Language Models in Autonomous Driving}
Recent advancements in Large Language Models (LLMs) and Vision-Language Models (VLMs) have demonstrated exceptional zero-shot reasoning and semantic understanding capabilities. Existing approaches, such as DriveVLM~\cite{tian2024drivevlm} and AutoVLA~\cite{zhou2025autovla} leverage VLMs for scene interpretation and instruction following. Recent methods, including Orion~\cite{fu2025orion}, ReCogDrive~\cite{li2025recogdrive}, and QwenVL2.5-based models~\cite{qwen25vl}, further scale these multi-modal capabilities to closed-loop planning. However, a critical limitation remains: generalist VLMs lack physical grounding~\cite{zhang2026vlm4vla}, struggling with precise 3D spatial-temporal dynamics and kinematic constraints. 

\subsection{World Models for Autonomous Driving}
Generative world models have emerged as a promising paradigm for predicting future scene evolution. Early works such as DriveGAN~\cite{kim2021drivegan} and DriveDreamer~\cite{wang2024drivedreamer} laid the foundation for driving simulation, while recent advancements such as Epona~\cite{zhang2025epona} and Vista~\cite{vista} have significantly improved the fidelity of generated future frames. DriveLaW~\cite{xia2025drivelaw} plans trajectories by strictly relying on fully synthesized future video frames, whereas WoTE~\cite{li2025end} evaluates and scores pre-generated trajectory candidates by simulating their future states within a BEV world model. However, these sequential dependencies inherently introduce inference latency, precluding their deployment in real-time applications.

\section{Methodology}
\label{sec:method}

\begin{figure*}[t]
    \centering
    \includegraphics[width=\textwidth]{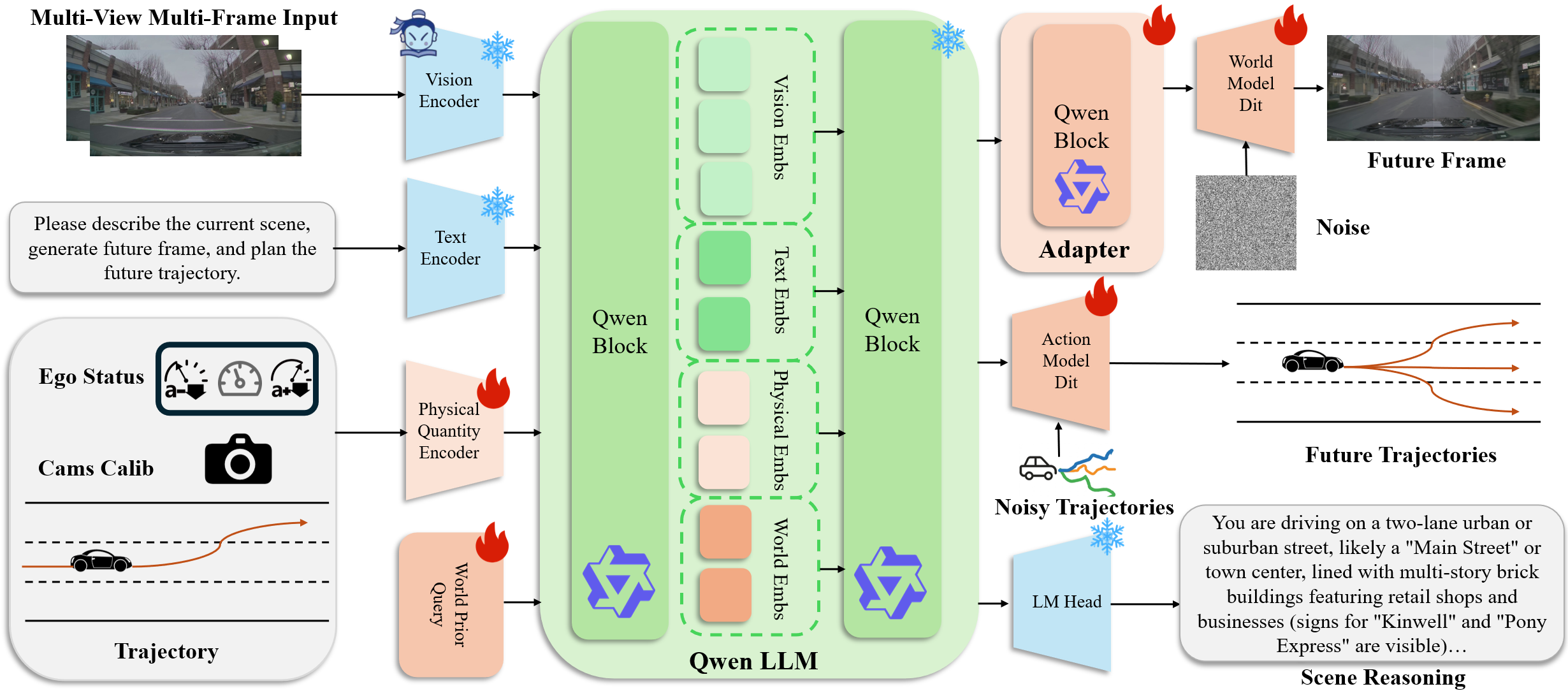} 
    \caption{\textbf{Overview of the UniPLM framework.} UniPLM integrates multi-view visual data, text instructions, and physical states into a unified semantic space. \textbf{(Left)} Multimodal inputs are processed by their respective encoders; notably, Physical Quantity Encoder projects ego-status and trajectory constraints directly into the VLM's embedding space. Additionally, World Prior Queries are appended to aggregate spatiotemporal scene dynamics. \textbf{(Center)} The frozen Qwen LLM backbone processes the concatenated hidden states. \textbf{(Right)} The framework efficiently supports three decoupled parallel tasks: (1) A World Model generates future frames via a DiT conditioned on adapter-refined features; (2) An Action Model predicts safe trajectories, explicitly guided by the spatiotemporal priors stored in the World Prior query via cross-attention; and (3) The frozen LM Head handles linguistic tasks such as driving explanations. Icons (snowflake and fire) denote frozen and trainable parameters, respectively.}
    \label{fig:overview}
\end{figure*}

We propose \textbf{UniPLM}, a unified Vision-Language World Model designed to jointly integrate future frame generation, trajectory planning, and scene reasoning within a lightweight architecture, as illustrated in Fig.~\ref{fig:overview}.

\subsection{Physical Quantity Encoder}
\label{sec:physical_quantity_encoder}



\vspace{1mm}
To ground the visual-language representations in the continuous physical world, we use a physical state set $\mathcal{P} = \{\mathbf{s}_{ego}, \mathbf{C}_{calib}, \tau_{hist}, \tau_{fut}\}$. Given the diverse numerical scales of these heterogeneous quantities, we first apply modality-specific normalization $\bar{\mathbf{x}} = \operatorname{Norm}_{x}(\mathbf{x})$, and add a learnable positional encoding $\mathbf{E}_{pos}$ to the normalized trajectories to capture temporal dynamics. We then concatenate these states and project them into the language model's latent dimension $D$ via MLP. The physical embeddings $\mathbf{E}_{phy} \in \mathbb{R}^{N \times D}$ are computed as:
\begin{equation}
\begin{aligned}
\mathbf{E}_{phy} = \operatorname{MLP}\Bigl(
  [&\bar{\mathbf{s}}_{ego}, \, \bar{\mathbf{C}}_{calib},
  \, \bar{\tau}_{hist} + \mathbf{E}_{pos}, \\
  &\mathbb{1}_{\text{WM}} \cdot
  (\bar{\tau}_{fut} + \mathbf{E}_{pos})]
\Bigr).
\end{aligned}
\end{equation}
where $[\cdot, \cdot]$ denotes feature concatenation, and $\mathbb{1}_{\text{WM}}$ is an indicator function that equals $1$ during World Model training and $0$ during action inference.
\vspace{1mm}

\vspace{1mm}
\subsection{World Prior Query}
A decoupled architecture is efficient but isolates the planner from the world model's predictive knowledge. To rebuild this link, we need a compact carrier that absorbs scene dynamics during generation and later hands them to the planner. We thus introduce a set of randomly-initialized learnable query embeddings $\mathbf{Q}_{world} \in \mathbb{R}^{N_q \times D}$ that serve a dual purpose: they aggregate spatiotemporal dynamics during world modeling and subsequently function as priors for the action model.

\vspace{1mm}
\subsection{Generative Vision-Language World Model}
\label{sec:world_model}

The World Model aims to learn the evolution of driving scenes. We formulate this as a conditional future frame generation task, predicting future frames given the context.

\vspace{1mm}
\noindent\textbf{Architecture.}
We leverage the efficient SANA~\cite{sana} architecture as our World Model Diffusion Transformer (DiT). To adapt the InternVL3~\cite{internvl3} representations for generation, we insert a lightweight Adapter module initialized with weights from the Qwen LLM layers, follow by UniLIP~\cite{tang2025unilip}. The adapter transforms the multimodal hidden states $\mathbf{H}_{mm}$ into conditioning signals $\mathbf{C}_{cond}$ for the DiT.

\vspace{1mm}
\noindent\textbf{Physically-Constrained Generation.}
We formulate future frame generation via Flow Matching, constrained by physical laws. Given a clean latent $\mathbf{z}_0$ and noise $\mathbf{\epsilon} \sim \mathcal{N}(\mathbf{0}, \mathbf{I})$, the forward probability path is defined as the linear interpolation $\mathbf{z}_t = (1 - t)\mathbf{z}_0 + t\mathbf{\epsilon}$ for $t \in [0, 1]$. We train a velocity network $\mathbf{v}_\theta$, initialized with the pre-trained SANA DiT, to transport the noise to the data distribution by minimizing the matching objective:
\begin{equation}
    \mathcal{L}_{world} = \mathbb{E}_{t, \mathbf{z}_0, \mathbf{\epsilon}}\left[ || \mathbf{v}_\theta(\mathbf{z}_t, t, \mathbf{C}_{cond}, \mathbf{E}_{phy}) - (\mathbf{\epsilon} - \mathbf{z}_0) ||_2^2 \right].
\end{equation}
Here, $t$ is sampled from a logit-normal distribution to prioritize intermediate transitions. Conditioned on the context $\mathbf{C}_{cond}$ and physical embeddings $\mathbf{E}_{phy}$ (explicitly encoding ego-states and trajectories), $\mathbf{v}_\theta$ is compelled to generate future scenes that are coherent with the vehicle's intended kinematics.

\vspace{1mm}
\noindent\textbf{Dual-Phase Spatiotemporal Fidelity Refinement.}
To address the distinct blurring of high-speed dynamic agents and the structural degradation of static elements over long horizons, we introduce a hybrid refinement mechanism spanning both the training and inference phases, inspired by\cite{vista,xia2025drivelaw}.

\vspace{1mm}
\noindent\textit{(i) Training: Dynamics-Aware Velocity Loss.}
Standard flow matching uniformly penalizes all spatial tokens, causing small, fast-moving agents to be overwhelmed by the static background. To recalibrate optimization, we propose a Dynamics-Aware Velocity Loss ($\mathcal{L}_{\text{dyn}}$). Operating efficiently in the compressed latent space, we compute a normalized motion map $M_{\text{motion}} = \text{Norm}(|\mathbf{z}^{(k)} - \mathbf{z}^{(k-1)}|)$ from adjacent ground-truth latents to proxy regional dynamics. Defining the predicted velocity as $\hat{\mathbf{v}} = \mathbf{v}_\theta(\mathbf{z}_t, t, \mathbf{C}_{cond}, \mathbf{E}_{phy})$ and the target vector field as $\mathbf{v}^* = \mathbf{\epsilon} - \mathbf{z}^{(k)}$, the objective is formulated as:
\begin{equation}
    \mathcal{L}_{\text{dyn}} = \mathbb{E}_{t, \mathbf{z}^{(k)}, \mathbf{\epsilon}}\left[ \left\| (\mathbf{1} + \alpha M_{\text{motion}}) \odot (\hat{\mathbf{v}} - \mathbf{v}^*) \right\|_2^2 \right],
\end{equation}
where $\odot$ denotes the Hadamard product and $\alpha$ controls dynamic sensitivity. By up-weighting high-motion tokens, $\mathcal{L}_{\text{dyn}}$ explicitly compels the network to prioritize the vector field fidelity of moving objects.

\vspace{1mm}
\noindent\textit{(ii) Inference: Adaptive Latent-Frequency Perturbation (LFP).}
To mitigate the over-smoothing caused by autoregressive error accumulation, we introduce a lightweight perturbation mechanism directly within the ODE integration loop, bypassing costly pixel-space decoding.

At each step $t$, we analytically estimate the clean latent as $\hat{\mathbf{z}}^{(k)} = \mathbf{z}_t - t \cdot \hat{\mathbf{v}}$. Since high-frequency variations in this semantic space correlate strongly with fragile structural edges, we isolate these regions using a discrete Laplacian kernel $\mathcal{K}_{\text{Lap}}$ with threshold $\tau$:
\begin{equation}
    M_{\text{freq}} = \mathbb{I}\left( |\mathcal{K}_{\text{Lap}} * \hat{\mathbf{z}}^{(k)}| > \tau \right),
\end{equation}
where $\mathbb{I}(\cdot)$ is the indicator function. We then inject targeted stochasticity into the deterministic ODE path:
\begin{equation}
    \mathbf{z}_t' = \mathbf{z}_t + \gamma_t \cdot M_{\text{freq}} \odot \mathbf{\epsilon}, \quad \mathbf{\epsilon} \sim \mathcal{N}(\mathbf{0}, \mathbf{I}),
\end{equation}
with $\gamma_t$ as a time-dependent decay factor. This localized perturbation compels the network to dynamically regenerate crisp details without disrupting the temporal consistency of the background.

\subsection{Diffusion-based Action Model}
\label{sec:action_model}

To handle the multi-modal uncertainty in open-world driving scenarios, we adopt a \textbf{Truncated Diffusion Policy}~\cite{liao2025diffusiondrive}. 
Unlike standard diffusion policies that start from pure Gaussian noise, our model refines trajectories from a learned anchor distribution. 



\begin{figure}[t]
    \centering
    \includegraphics[width=1\linewidth]{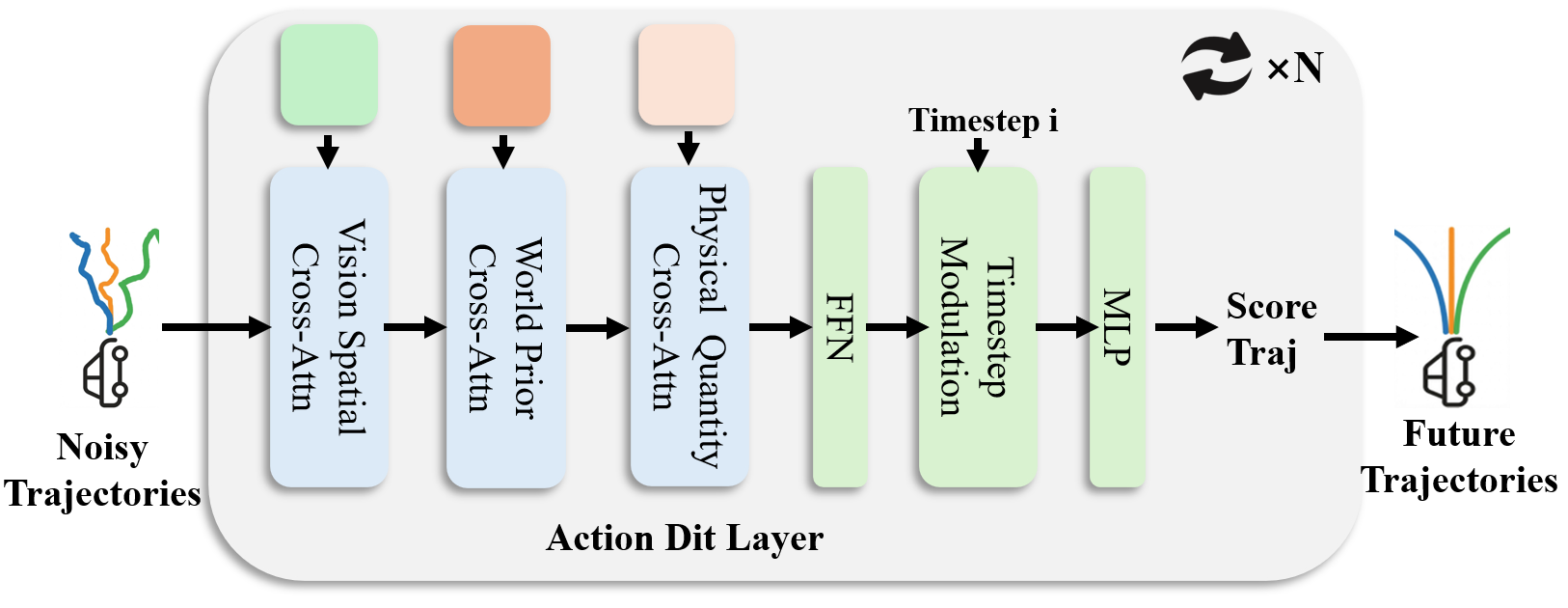}
    \caption{\textbf{Architecture of the Action DiT Layer.} 
    The module iteratively refines noisy trajectories via a cascaded multi-modal interaction design. 
    }
    \label{fig:action_dit_layer}
\end{figure}

\vspace{1mm}
\noindent\textbf{Hierarchical Multi-Modal Interaction.}
As illustrated in Fig~\ref{fig:action_dit_layer}, we design the decoder layer to bridge the domain gap between 2D visual features and 3D planning queries early in the pipeline, followed by high-level semantic and physical refinements.

\noindent\textit{(i) VLM-Guided Deformable Interaction.}

A core challenge in VLM-based planning is the lack of explicit Bird's-Eye-View (BEV) features. We propose a Projection-based Deformable Cross-Attention (DCA) to bridge the 3D trajectory space and 2D perspective view (PV) features.
For each waypoint $\mathbf{p}_{3d} = (x, y, z)$ in the noisy trajectory query $\tau_{noise}$, we project it onto the $v$-th camera plane using the extrinsic $\mathbf{T}_{ext}^{(v)}$ and intrinsic $\mathbf{K}_{int}^{(v)}$ matrices:
\begin{equation}
    \mathbf{u}_{2d}^{(v)} = \Pi\left( \mathbf{K}_{int}^{(v)} \cdot \mathbf{T}_{ext}^{(v)} \cdot \mathbf{p}_{3d} \right).
\end{equation}
The visual features are then sampled from the VLM's feature maps $\mathbf{F}_{vlm}$ at these projected locations $\mathbf{u}_{2d}$, enabling the planner to attend to geometrically corresponding regions without explicit BEV transformation:
\begin{equation}
    \mathbf{H}_{vis} = \text{DCA}(\text{MLP}(\boldsymbol{\tau}_{noise}), \mathbf{u}_{2d}, \mathbf{F}_{vlm}).
\end{equation}
By prioritizing this interaction, the planner initializes its context with rich semantic cues (e.g., traffic lights, road signs) directly from the visual space.

\noindent\textit{(ii) World Model Prior Injection.}

With the visual context $\mathbf{H}_{vis}$ established, we incorporate the scene evolution priors from the World Model.
We utilize the World Prior Queries $\mathbf{Q}_{world}$, which aggregate spatiotemporal dynamics from the pre-training stage. The visual features are refined to anticipate future hazards:
\begin{equation}
    \mathbf{H}_{world} = \text{CrossAttn}(\mathbf{H}_{vis}, \mathbf{Q}_{world}).
\end{equation}

\noindent\textit{(iii) Physical Query Alignment.}

Finally, to enforce kinematic feasibility, the refined features interact with the ego-vehicle's dynamic state, encoded as Physical Queries $\mathbf{Q}_{phys}$. This step acts as a dynamic gate, ensuring the planned trajectory aligns with the vehicle's current velocity and steering capabilities:
\begin{equation}
    \mathbf{H}_{final} = \text{CrossAttn}(\mathbf{H}_{world}, \mathbf{Q}_{phys}).
\end{equation}
This hierarchical design mimics the human driving process: perceiving the scene, anticipating dynamics, and finally executing feasible controls.

\noindent\textbf{Optimization Objective.}
\label{sec:loss}
To train our multi-modal planner, we employ a ``Winner-Takes-All'' strategy that encourages mode diversity while ensuring precise trajectory regression. We utilize a fixed set of learnable anchors $\mathcal{A} = \{\mathbf{a}_k\}_{k=1}^K$ to represent potential driving modes. During training, we first assign the ground-truth trajectory $\boldsymbol{\tau}_{gt}$ to the optimal anchor index $k^*$ by minimizing the Euclidean distance in the trajectory space:
\begin{equation}
    k^* = \mathop{\arg\min}_{k \in \{1, \dots, K\}} \|\mathbf{a}_k - \boldsymbol{\tau}_{gt} \|_2.
\end{equation}
Based on this assignment, the total objective $\mathcal{L}_{Action}$ is formulated as a weighted sum of the mode classification loss and the trajectory regression loss. We employ Focal Loss to handle the class imbalance for mode selection, and apply an $L_1$ regression loss exclusively to the predicted trajectory $\hat{\boldsymbol{\tau}}_{k^*}$ of the winning anchor:
\begin{equation}
    \mathcal{L}_{Action} = \lambda_{cls} \underbrace{\text{Focal}(\hat{\mathbf{s}}, \mathbf{y}_{k^*})}_{\mathcal{L}_{cls}} + \lambda_{reg} \underbrace{\| \hat{\boldsymbol{\tau}}_{k^*} - \boldsymbol{\tau}_{gt} \|_1}_{\mathcal{L}_{reg}},
\end{equation}
where $\hat{\mathbf{s}}$ denotes the predicted confidence scores, $\mathbf{y}_{k^*}$ is the one-hot target vector, and $\lambda_{cls}, \lambda_{reg}$ are balancing coefficients. This selective regression strategy prevents mode collapse by allowing non-target branches to explore alternative behaviors without penalization.

The Action Model employs a cascade of $L=3$ iterative DiT layers to refine the trajectory $\tau_{pred}$ and predict a confidence score, balancing performance and inference latency.

\subsection{Language Head}
Since our task-specific modules (World Model DiT, Action DiT) are decoupled from the backbone via adapters, the original linguistic capabilities of VLM are preserved. We utilize the frozen LM Head to perform Visual Question Answering (VQA) and driving explanations, enabling interpretable decision-making.

\section{Experiments}

\subsection{Experimental Setup}

\noindent\textbf{Datasets.} 
To ensure robust world modeling and precise planning capabilities, we leverage two distinct datasets tailored for different training phases.

\noindent\textit{Pre-training: PhysicalAI-Autonomous-Vehicles~\cite{nvidia_physicalai}.} 
To learn generalizable scene dynamics, we conduct large-scale pre-training on the NVIDIA PhysicalAI dataset. 
This massive collection comprises 306,152 clips of 20 seconds each, totaling approximately 1,700 hours of driving footage across 25 countries.
For our World Model pre-training, we specifically utilize the image streams downsampled to 2Hz.

\noindent\textit{Planning Benchmark: NAVSIM~\cite{dauner2024navsim}.} 
For downstream planning evaluation, we utilize the NAVSIM benchmark, a planning-oriented dataset derived from OpenScene~\cite{openscene2023}.

\noindent\textbf{Metrics.} 
We evaluate both the visual fidelity of the generated world and the safety of the planned trajectories.
For visual fidelity we adopt the Fréchet Inception Distance (FID) to quantify the realism of the generated future frames.
For planning performance following the official NAVSIM protocol, we employ non-reactive simulation for closed-loop evaluation. We report the PDM Score (PDMS), a composite metric aggregating No At-Fault Collisions (NC), Drivable Area Compliance (DAC), Time-to-Collision (TTC), Comfort (Comf.), and Ego Progress (EP)~\cite{liao2025diffusiondrive}. Models are trained on the \texttt{navtrain} split and evaluated on \texttt{navtest}.
To ensure our task-specific training does not compromise general capabilities, we additionally evaluate UniPLM on standard VLM benchmarks, including SEED~\cite{li2023seed}, MM-Vet~\cite{yu2023mm}, MMMU~\cite{yue2024mmmu}, and MMBench~\cite{liu2024mmbench}.

\begin{table*}[t]
  \centering
  \caption{
  \textbf{Quantitative comparison on the NAVSIM \textit{Navtest} benchmark.} 
  We evaluate \textbf{UniPLM} against SOTA baselines across three categories: Traditional E2E, VLM-based, and World Model (WM)-based methods. 
  All models are evaluated using closed-loop metrics. 
  \textbf{Bold} and \underline{underlined} indicate the best and second-best performance, respectively.
  \label{tab:navsim_results}
  }
  \setlength{\tabcolsep}{4pt}
  \resizebox{\textwidth}{!}{%
  \begin{tabular}{@{}l|c|cc|cc|ccc|cc@{}}
      \toprule
      \textbf{Method} & \textbf{Ref} & \textbf{Image} & \textbf{Lidar} & \textbf{NC$\uparrow$} & \textbf{DAC$\uparrow$} & \textbf{TTC$\uparrow$} & \textbf{Comf.$\uparrow$} & \textbf{EP$\uparrow$} & \textbf{PDMS$\uparrow$} \\
      \midrule
      Human & - & &  & 100 & 100 & 100 & 99.9 & 87.5 & \cellcolor{gray!30} 94.8 \\
      \midrule
      \multicolumn{8}{@{}l}{\raggedright \textit{Traditional E2E-based Methods}} \\
      VADv2-$\mathcal{V}_{\text{8192}}$~\cite{chen2024vadv2} & arXiv'24 & \checkmark &  &  97.2 & 89.1 & 91.6 & \textbf{100} & 76.0 &\cellcolor{gray!30}  80.9 \\
      UniAD~\cite{uniad} & CVPR'23 & \checkmark &    & 97.8 & 91.9 & 92.9 & \textbf{100} & 78.8 & \cellcolor{gray!30} 83.4 \\
      TransFuser~\cite{chitta2022transfuser} & TPAMI'23 & \checkmark & \checkmark   & 97.7 & 92.8 & 92.8 & \textbf{100} & 79.2 & \cellcolor{gray!30} 84.0 \\
      PARA-Drive~\cite{weng2024drive} & CVPR'24 & \checkmark &  & 97.9 & 92.4 & 93.0 & 99.8 & 79.3 & \cellcolor{gray!30} 84.0 \\
      Hydra-MDP-$\mathcal{V}_{\text{8192}}$-W-EP~\cite{li2024hydra}  & arXiv'24 & \checkmark & \checkmark  & 98.3 & 96.0 & 94.6 & \textbf{100} & 78.7 & \cellcolor{gray!30} 86.5 \\
      DiffusionDrive~\cite{liao2025diffusiondrive}  & CVPR'25 & \checkmark & \checkmark & 98.2 & 96.2 & 94.7 & \textbf{100} & \underline{82.2} & \cellcolor{gray!30} 88.1 \\
      \midrule
      \multicolumn{8}{@{}l}{\raggedright \textit{VLM-based Methods}} \\
      AutoVLA-3B~\cite{zhou2025autovla} & NeurIPS'25 & \checkmark &  &  96.9 & 92.4 & 88.1 & 99.1 & 75.8 & \cellcolor{gray!30} 80.5 \\
      QwenVL2.5-8B~\cite{qwen25vl}& arXiv'25 & \checkmark &  &  97.8 & 92.1 & 92.8 & \textbf{100} & 78.3 & \cellcolor{gray!30} 83.3 \\
      InternVL3-8B~\cite{zhu2025internvl3}& arXiv'25 & \checkmark &  &  97.0 & 92.4 & 91.8 & \textbf{100} & 78.9 & \cellcolor{gray!30} 83.3 \\
      ReCogDrive-8B-IL~\cite{li2025recogdrive}& ICLR'26 & \checkmark &  &  98.3 & 94.8 & 94.2 & \textbf{100} & 80.9 & \cellcolor{gray!30} 86.5 \\
      \textbf{UniPLM-1B(Ours)} & - & \checkmark &  & \textbf{99.1} & \underline{96.9} & \underline{95.9} & \textbf{100} & \textbf{84.1} & \cellcolor{gray!30} \textbf{89.7} \\
      \midrule
      \multicolumn{8}{@{}l}{\raggedright \textit{WM-based Methods}} \\
      DrivingGPT~\cite{chen2025drivinggpt} & arXiv'24 & \checkmark &  &  98.9 & 90.7 & 94.9 & 95.6 & 79.7 & \cellcolor{gray!30} 82.4 \\
      LAW~\cite{li2024enhancing} & ICLR'25 & \checkmark &  &  96.4 & 95.4 & 88.7 & \underline{99.9} & 81.7 & \cellcolor{gray!30} 84.6 \\
      World4Drive~\cite{zheng2025world4drive}  & ICCV'25 & \checkmark &  &  97.4 & 94.3 & 92.8 & \textbf{100} & 79.9 & \cellcolor{gray!30} 85.1 \\
      Epona~\cite{zhang2025epona}  & ICCV'25 & \checkmark &  &  97.9 & 95.1 & 93.8 & \underline{99.9} & 80.4 & \cellcolor{gray!30} 86.2 \\
      Resim~\cite{yang2025resim} & NeurIPS'25 & \checkmark &  &  -- & -- & -- & -- & -- & \cellcolor{gray!30} 86.6 \\
      WoTE~\cite{li2025end} & ICCV'25 & \checkmark & \checkmark & 98.5 & 96.8 & 94.9 & \underline{99.9} & 81.9 & \cellcolor{gray!30} 88.3 \\
      PWM~\cite{zhao2025forecasting} & NeurIPS'25 & \checkmark &  &  98.6 & 95.9 & 95.4 & \textbf{100} & 81.8 & \cellcolor{gray!30} 88.1 \\
      DriveLaW~\cite{xia2025drivelaw}& CVPR'26 & \checkmark &  & \underline{99.0} & \textbf{97.1} & \textbf{96.7} & \textbf{100} & 81.3 & \cellcolor{gray!30} 89.1 \\
      \textbf{UniPLM-1B(Ours)} & - & \checkmark &  & \textbf{99.1} & \underline{96.9} & \underline{95.9} & \textbf{100} & \textbf{84.1} & \cellcolor{gray!30} \textbf{89.7} \\
      \bottomrule
  \end{tabular}
  }
  \label{tab:comparison_modified}
\end{table*}

\begin{table*}[t]
\centering
\caption{\textbf{Quantitative evaluation of frame generation on the front view of the PhysicalAI-Autonomous-Vehicles validation set.} Baselines are DriveGAN~\cite{kim2021drivegan}, DriveDreamer~\cite{wang2024drivedreamer}, DrivingGPT~\cite{chen2025drivinggpt}, FSDrive~\cite{zeng2025futuresightdrive}, Epona~\cite{zhang2025epona}, and Vista~\cite{vista}.}
\label{tab:prediction_fidelity}
\begin{tabular*}{\textwidth}{@{\extracolsep{\fill}}lccccccc@{}}
\toprule
\textbf{Metric} & DriveGAN & DriveDreamer & DrivingGPT & FSDrive & Epona & Vista & \textbf{UniPLM-1B} \\
\midrule
\textbf{FID} $\downarrow$ & 69.3 & 49.6 & 11.9 & 9.7 & 7.1 & 6.4 & \textbf{6.1} \\
\bottomrule
\end{tabular*}
\end{table*}

\begin{table}[t]
  \centering
  \caption{
  \textbf{General VLM benchmark evaluation.}}
  \label{tab:vlm_benchmarks}
  \setlength{\tabcolsep}{3pt}
  \footnotesize
  \begin{tabular}{@{}l|ccc@{}}
      \toprule
      \textbf{Benchmark} & \textbf{BLIP3-o} & \textbf{InternVL3} & \textbf{UniPLM-1B} \\
      \midrule
      SEED$\uparrow$ & 73.8 & \textbf{75.0} & \textbf{75.0} \\
      MM-Vet$\uparrow$ & 60.1 & \textbf{62.2} & \textbf{62.2} \\
      MMMU$\uparrow$ & 46.6 & 48.2 & \textbf{48.7} \\
      MMBench$\uparrow$ & 78.6 & 80.6 & \textbf{80.7} \\
      \bottomrule
  \end{tabular}
\end{table}

\noindent\textbf{Implementation Details:}We adopt InternVL3-1B~\cite{internvl3} as our VLM backbone, initialized with pre-trained weights from UniLIP~\cite{tang2025unilip}. 
Specifically, InternVL3-1B utilizes a 300M-parameter InternViT as the visual encoder for the Qwen2.5 Large Language Model. 
For the World Model's Diffusion Transformer (DiT), we leverage the architecture of 6 layers from the InternVL3-1B LLM, retaining their weights to serve as a trainable Adapter. 
The DiT backbone is initialized using SANA-0.6B~\cite{sana}.
Our training pipeline consists of two stages: For world model pretraining, we train on the PhysicalAI-Autonomous-Vehicles dataset~\cite{nvidia_physicalai} using 8 NVIDIA A100 GPUs. The input consists of multi-view images (resolution $448 \times 896$) from two timestamps (2Hz), combined with ego status and historical-to-goal trajectories. We use the Adam optimizer with a batch size of 512 and a cosine learning rate decay schedule ranging from $2 \times 10^{-4}$ to $1 \times 10^{-5}$.
For action DiT fine-tuning, we employ 32 clustered anchors for trajectory generation. This module is trained on the NAVSIM benchmark~\cite{dauner2024navsim} for 60 epochs on 8 NVIDIA RTX 4090 GPUs. We utilize a batch size of 16, maintaining the same optimizer and learning rate schedule ranging from $1 \times 10^{-4}$ to $1 \times 10^{-5}$ as the pre-training stage.
During inference, we perform 3 denoising steps to refine the trajectory anchors and select the one with the highest confidence score as the final output.

\subsection{Main Results}

\begin{figure*}[t]
  \centering
  \includegraphics[width=1\linewidth]{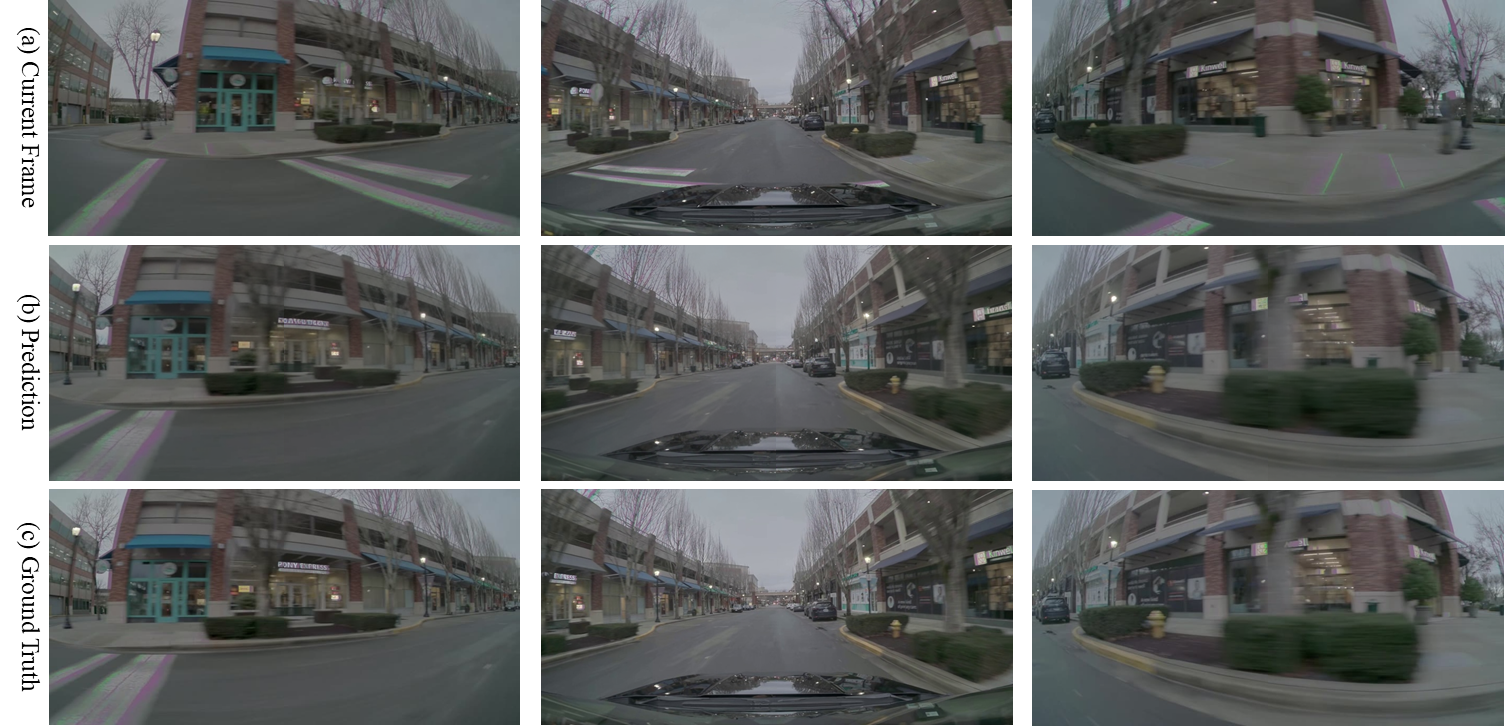}
  \caption{\textbf{Multi-view generation fidelity comparison.} From up to bottom: Current Frame, Generated Prediction, and Ground Truth. Our model achieves pixel-level alignment with the ground truth, preserving fine-grained details such as road textures and distant vehicle geometries.}
  \label{fig:multiview_comparison}
\end{figure*}

\noindent\textbf{Quantitative Analysis on NAVSIM.} 
We compare against state-of-the-art methods on the NAVSIM \texttt{navtest} benchmark in Tab.~\ref{tab:navsim_results}.
Among reinforcement-learning-free (RL-free) methods, our compact UniPLM-1B establishes state-of-the-art planning performance, reaching a PDM Score (PDMS) of 89.7 that surpasses all baselines across Traditional E2E, VLM-based, and World Model-based categories.

\noindent\textit{Comparison with VLM-based Methods.}
Despite its compact 1B backbone, UniPLM outperforms the imitation-learning variant ReCogDrive-8B-IL~\cite{li2025recogdrive} (PDMS 86.5) by +3.2 under the same RL-free setting, validating our lightweight architecture and controllable generation mechanism.

\noindent\textit{Comparison with World Model Baselines.}
We outperform the strong baseline PWM~\cite{zhao2025forecasting} (PDMS 88.1) by +1.6 and surpass the previous best-performing method DriveLAW~\cite{xia2025drivelaw} (PDMS 89.1).
Specifically, while DriveLAW exhibits slightly higher scores in conservative metrics like DAC and TTC, UniPLM achieves the highest No At-Fault Collision (NC) rate of 99.1\% and a superior Ego Progress (EP) of 84.1. 

\noindent\textit{Comparison with Traditional E2E Methods.}
UniPLM outperforms the best traditional method DiffusionDrive~\cite{liao2025diffusiondrive} by +1.6 in PDMS. 
Notably, our method shows significant gains in driving progress (EP 84.1 vs. 82.2), highlighting the benefit of leveraging a generative world model for long-horizon planning.

\noindent\textbf{Quantitative Analysis on Future Frame Generation.}
We further evaluate the visual fidelity of future frame prediction on the \textit{PhysicalAI-Autonomous-Vehicles} validation set.
As shown in Table~\ref{tab:prediction_fidelity}, UniPLM-1B achieves a new state-of-the-art FID of 6.1, surpassing the strongest diffusion baseline Vista~\cite{vista} (6.4) and recent methods such as Epona~\cite{zhang2025epona} (7.1) and FSDrive~\cite{zeng2025futuresightdrive} (9.7).

\noindent\textbf{General VLM Capabilities.}
To verify that our training pipeline preserves general visual understanding, we evaluate on standard VLM benchmarks. As shown in Table~\ref{tab:vlm_benchmarks}, UniPLM-1B matches or exceeds InternVL3-1B and Blip3-o-4B across SEED, MM-Vet, MMMU, and MMBench, validating that the world model pretraining enhances task-specific performance without compromising foundational VLM capabilities.

\begin{figure}[t]
  \centering
  \includegraphics[width=1\linewidth]{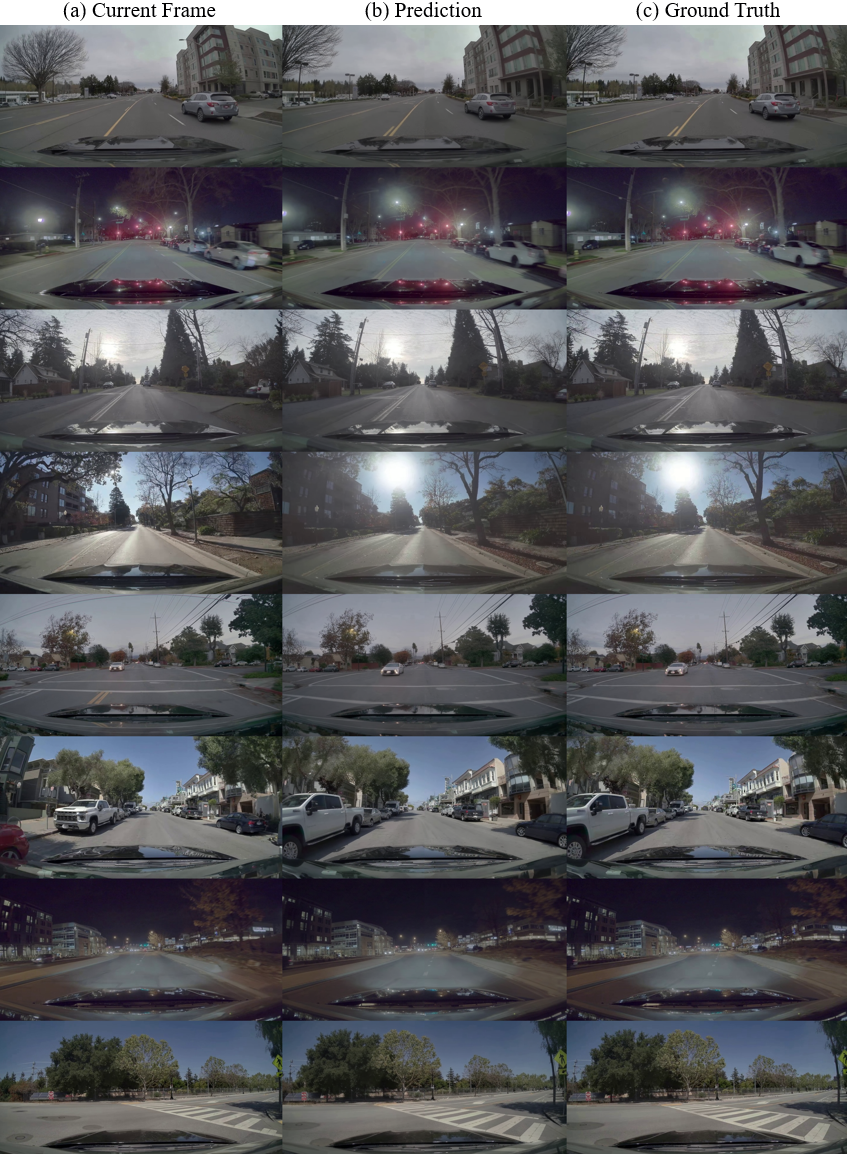}
  \caption{
  \textbf{Qualitative results of future frame generation of front view.}
  \label{fig:front_view_compare}
  }
\end{figure}

\begin{figure}[t]
  \centering
  \includegraphics[width=1\linewidth]{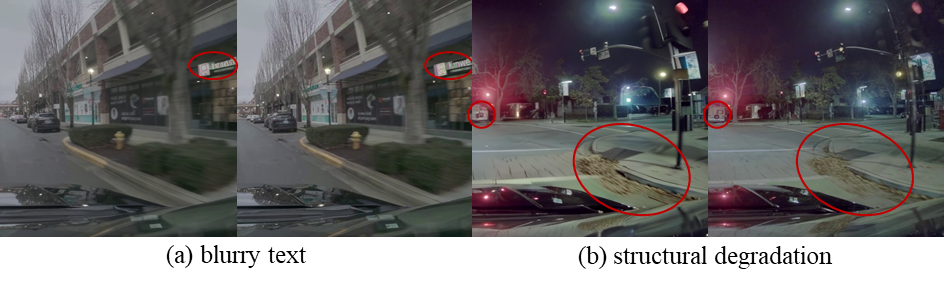} 
  \caption{
  \textbf{Visualization of failure cases.}
  \label{fig:failure_cases}
  }
\end{figure}

\subsection{Ablation Study}
\label{sec:ablation}

\begin{table}[t]
  \centering
  \caption{
  \textbf{Component-wise ablation of the UniPLM Action Model.} 
  \label{tab:ablation_progressive}
  }
  \renewcommand{\arraystretch}{1} 
  \setlength{\tabcolsep}{1pt}
  \footnotesize
  \resizebox{\columnwidth}{!}{%
  \begin{tabular}{@{}l|cccccc@{}} 
      \toprule
      \multirow{2}{*}{\textbf{Component}} & \multicolumn{6}{c}{\textbf{Metrics}} \\
      \cmidrule(l){2-7}
       & \textbf{NC$\uparrow$} & \textbf{DAC$\uparrow$} & \textbf{TTC$\uparrow$} & \textbf{Comf.$\uparrow$} & \textbf{EP$\uparrow$} & \textbf{PDMS$\uparrow$} \\
      \midrule
      Baseline & 97.3 & 94.7 & 93.0 & 99.5 & 76.2 & \cellcolor{gray!30} 83.7 \\
      + Physical Query Align. & 98.1 & 95.6 & 95.2 & 99.8 & 79.2 & \cellcolor{gray!30} 86.5 \\
      + VLM-Guided DCA & 98.3 & 96.8 & \textbf{96.1} & \textbf{100} & 80.4 & \cellcolor{gray!30} 87.8 \\
      \midrule
      \multicolumn{7}{@{}l}{\textit{+ World Prior Injection}} \\
      \hspace{12pt}Base & 98.9 & \textbf{97.4} & 95.7 & \textbf{100} & 82.0 & \cellcolor{gray!30} 89.2 \\
      \hspace{12pt}DP-SFR & \textbf{99.1} & 96.9 & 95.9 & \textbf{100} & \textbf{84.1} & \cellcolor{gray!30} \textbf{89.7} \\
      \bottomrule
  \end{tabular}
  }
\end{table}

\begin{table}[t]
  \centering
  \caption{
  \textbf{Impact of visual context on planning performance.} 
  \label{tab:ablation_camera_views}
  }
  \renewcommand{\arraystretch}{1}
  \setlength{\tabcolsep}{1pt}
  \footnotesize
  \begin{tabular}{@{}lc|cccccc@{}} 
      \toprule
      \textbf{Configuration} & \textbf{Num.} & \textbf{NC$\uparrow$} & \textbf{DAC$\uparrow$} & \textbf{TTC$\uparrow$} & \textbf{Comf.$\uparrow$} & \textbf{EP$\uparrow$} & \textbf{PDMS$\uparrow$} \\
      \midrule
      Full Set & 7 & 98.4 & 95.6 & 95.1 & 99.9 & \textbf{84.4} & \cellcolor{gray!30} 88.9 \\
      Front Only & 1 & 98.6 & 96.3 & 95.4 & \textbf{100} & 84.3 & \cellcolor{gray!30} 89.3 \\
      Front+Cross & \textbf{3} & \textbf{99.1} & \textbf{96.9} & \textbf{95.9} & \textbf{100} & 84.1 & \cellcolor{gray!30} \textbf{89.7} \\
      \bottomrule
  \end{tabular}
\end{table}

\begin{table}[t]
  \centering
  \caption{
  \textbf{Impact of training view diversity on generation fidelity.}
  \label{tab:ablation_fid_views}
  }
  \renewcommand{\arraystretch}{1}
  \setlength{\tabcolsep}{2pt}
  \footnotesize
  \begin{tabular}{@{}lc|c@{}} 
      \toprule
      \textbf{Training Configuration} & \textbf{Num. Cameras} & \textbf{FID $\downarrow$} \\
      \midrule
      Full Set & 7 & 11.3 \\
      Front + Cross & 3 & 8.6 \\
      Front Only & \textbf{1} & \textbf{6.1} \\
      \bottomrule
  \end{tabular}
\end{table}

\begin{table}[t]
  \centering
  \small
  \caption{
  \textbf{Effectiveness of fidelity refinement strategies.}}
  \label{tab:ablation_fid_simple}
  \begin{tabular}{@{}l|c@{}}
      \toprule
      \textbf{Configuration} & \textbf{FID $\downarrow$} \\
      \midrule
      Baseline (MSE Only) & 7.8 \\
      + Dynamics-Aware Loss & 6.9 \\
      + Adaptive LFP & \textbf{6.1} \\
      \bottomrule
  \end{tabular}
\end{table}


\vspace{1mm}
\noindent\textbf{Effectiveness of Action Model Components.}
Table~\ref{tab:ablation_progressive} shows the progressive gains from each action-model component. The baseline VLM planner achieves a PDMS of 83.7. Physical Query Alignment grounds semantic features in vehicle kinematics, improving NC from 97.3 to 98.1 and DAC from 94.7 to 95.6, and raises PDMS to 86.5. VLM-Guided DCA projects 3D planning queries onto 2D image planes so attention focuses on geometrically consistent regions. It further raises PDMS to 87.8 and EP from 79.2 to 80.4. Adding World Prior Injection increases PDMS to 89.2, showing that spatiotemporal dynamics learned during world-model pretraining provide a useful planning prior. Finally, Dual-Phase Spatiotemporal Fidelity Refinement (DP-SFR), which combines the Dynamics-Aware Loss during training with Adaptive LFP at inference, raises PDMS to 89.7 and EP to 84.1.

\noindent\textbf{Visual Context Trade-off.}
We observe a distinct trade-off between semantic context and model capacity. 
For planning (Table~\ref{tab:ablation_camera_views}), the 3-camera setup is optimal (PDMS 89.7), balancing necessary lateral context against the ``visual noise'' introduced by the full 7-camera set.
Conversely, for generation (Table~\ref{tab:ablation_fid_views}), the single-view model achieves the highest fidelity (FID 6.1). Increasing views to 7 degrades performance (FID 11.3) due to capacity dilution.

\noindent\textbf{Fidelity Refinement.}
Table~\ref{tab:ablation_fid_simple} validates our dual-phase strategy. 
The Dynamics-Aware Loss improves structural clarity (FID $7.8 \!\to\! 6.9$) by prioritizing gradients on high-motion regions. 
Subsequently, Adaptive LFP further reduces FID to 6.1 by adaptively reinforcing texture fidelity in degraded regions.

\subsection{Qualitative Visualization of Model Predictions}
\label{sec:qualitative_viz}


\begin{figure}[t]
  \centering
  \includegraphics[width=1\linewidth]{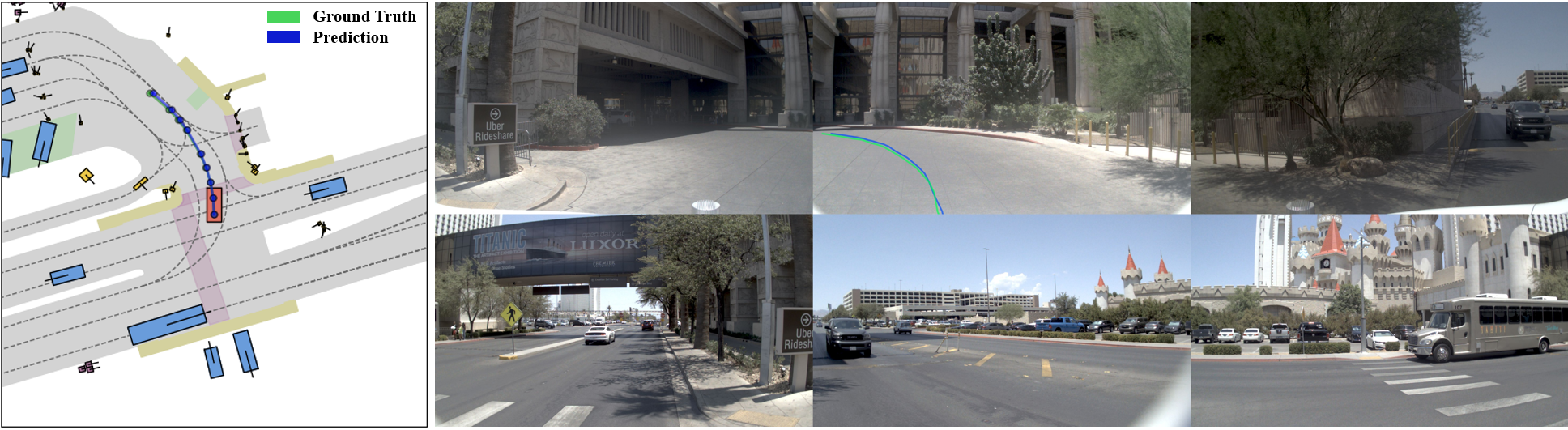}
  \caption{
  \textbf{Qualitative results of planning trajectories on NAVSIM.}
  \label{fig:navsim_viz}
  }
\end{figure}

\vspace{1mm}
\noindent\textbf{Planning Trajectory Visualization.}
As illustrated in Fig.~\ref{fig:navsim_viz}, UniPLM generates trajectories with smooth curvature transitions and robust adherence to drivable area boundaries across diverse scenarios.

\vspace{1mm}
\noindent\textbf{High-Fidelity Detail.}
Fig.~\ref{fig:multiview_comparison} and Fig.~\ref{fig:front_view_compare} compare the current observation, our generated frames, and the ground truth (GT) across multiple views. Our method closely matches the GT in both low-frequency semantics and high-frequency details.

\vspace{1mm}
\noindent\textbf{Failure Case Analysis.}
As shown in Fig.~\ref{fig:failure_cases}, we observe two main limitations:
1) \textit{Typographical Illegibility}: constrained by the latent-space resolution, the model fails to reconstruct legible text on small objects (e.g., road signs).
2) \textit{Long-Horizon Drift}: autoregressive generation accumulates error, so in rollouts exceeding 4 seconds minor geometric distortions in the far-field background compound.

\section{Conclusion}

We present UniPLM, a unified framework that jointly integrates generative World Models and trajectory planning within one VLM backbone. By introducing World Prior Injection and a Physical Quantity Encoder, UniPLM bridges the gap between semantic reasoning and physical dynamics, ensuring feasible planning without the latency bottleneck of serial future frame generation. 
Future work will focus on addressing current limitations in high-frequency detail reconstruction (e.g., small text) and mitigating geometric drift in long-horizon rollouts.

\bibliography{submission}

\end{document}